\documentclass[lettersize,journal]{IEEEtran}

\usepackage{amsmath,amssymb,amsfonts}
\usepackage{algorithmic}
\usepackage{algorithm}
\usepackage{array}
\usepackage[caption=false,font=normalsize,labelfont=sf,textfont=sf]{subfig}
\usepackage{textcomp}
\usepackage{stfloats}
\usepackage{url}
\usepackage{graphicx}
\usepackage{cite}
\usepackage{booktabs}
\usepackage{multirow}
\usepackage{enumitem}
\usepackage{hyperref}
\usepackage{xcolor}
\begin{document}

\title{Adaptive Digital Twins of Social Media Users: A Reflective LLM Framework for Long-Horizon Behavior Modeling}

\author{Wenyao~Sun$^{*}$,
        Kai~Qiao$^{*}$,
        Zhengyan~Wang,
        Yongmao~Zhang,
        Dekui~Ma,
        Jian~Chen,
        and~Bin~Yan%
\thanks{$^{*}$Wenyao Sun and Kai Qiao contributed equally to this work.}%
\thanks{All authors are with Information Engineering University, Zhengzhou, Henan 450001, China (e-mail: ybspace@hotmail.com).}%
\thanks{Corresponding author: Bin Yan.}}

\markboth{}%
{Sun \MakeLowercase{\textit{et al.}}: Adaptive Digital Twins of Social Media Users}

\maketitle

\begin{abstract}
Reliable social simulation depends on high-fidelity individual behavior models, yet existing approaches represent users with static profiles that cannot capture the temporal evolution of preferences, emotions, and expression styles. This mismatch between static representations and dynamic reality undermines the credibility of downstream aggregate simulations such as opinion diffusion and information cascades. We propose a reflective digital twin framework that treats the user profile as an editable natural-language structure and updates it through a reflective optimization loop driven by large language models (LLMs). At each prediction step, the framework compares predicted behavior with observed behavior, analyzes discrepancies, and generates targeted profile edits, enabling continuous data-driven evolution of the digital twin. We construct SocialTwin, a six-month longitudinal corpus from 256 real social media users containing 520,807 collected posts, and evaluate the framework on 25,600 chronologically selected repost records. Experiments show that the proposed framework outperforms four representative external baselines on all nine metrics and achieves statistically significant improvements over all four mechanism ablations: all 36 paired comparisons yield positive effect sizes, with 30/36 Bonferroni significant and 36/36 BH FDR significant under Wilcoxon signed-rank tests. The framework generalizes across seven LLMs from three model families (7B--300B) with consistent performance ordering in 21/21 model-metric combinations. Human evaluation validates LLM metric reliability (Pearson $r = 0.623$--$0.787$, $p < 0.001$). These results demonstrate that adaptive digital twins provide more reliable individual building blocks for computational social systems.
\end{abstract}

\begin{IEEEkeywords}
Computational social systems, social digital twin, dynamic user modeling, large language models, reflective optimization, behavior simulation.
\end{IEEEkeywords}

\section{Introduction}
\label{sec:intro}

\IEEEPARstart{S}{ocial} simulation has become a central tool in computational social systems research, enabling the study of opinion dynamics, information cascades, and collective behavior at scale~\cite{lazer2009computational,conte2012manifesto}. Agent-based models, in particular, underpin applications ranging from misinformation tracking to policy impact assessment. The reliability of these simulations, however, depends critically on the fidelity of individual behavior models: if the simulated agents do not capture how real users think, react, and evolve, the emergent group-level phenomena will be unreliable.

A persistent bottleneck lies in \emph{individual user modeling}. Traditional approaches---whether collaborative filtering~\cite{koren2009matrix}, deep interest networks~\cite{zhou2018deep,zhou2019deep}, or sequential recommendation models~\cite{sun2019bert4rec,fan2021continuous}---represent users as fixed-dimensional embedding vectors learned from historical interactions. These static representations assume that user characteristics are time-invariant, an assumption that breaks down over long horizons where users' interests, emotional orientations, and expression styles shift with life events, trending topics, and social context~\cite{kumar2019predicting}. The resulting gap between static models and dynamic users undermines the credibility of downstream social simulations.

Recent advances in large language models (LLMs) have opened a new paradigm. Generative agent frameworks~\cite{park2023generative,gao2023s3,wang2023recagent} use natural-language descriptions to configure simulated agents, and have demonstrated emergent social phenomena in controlled environments. Methods such as OM-COT~\cite{li2025omcot} and CCP~\cite{schwager2025ccp} further use behavioral histories or memory mechanisms for user simulation. However, these approaches still configure each agent with a \emph{fixed} profile determined before simulation begins. The profile itself never updates in response to observed behavioral data, meaning the digital twin gradually drifts away from the evolving real user over long time horizons.

\begin{figure}[!t]
\centering
\includegraphics[width=\linewidth]{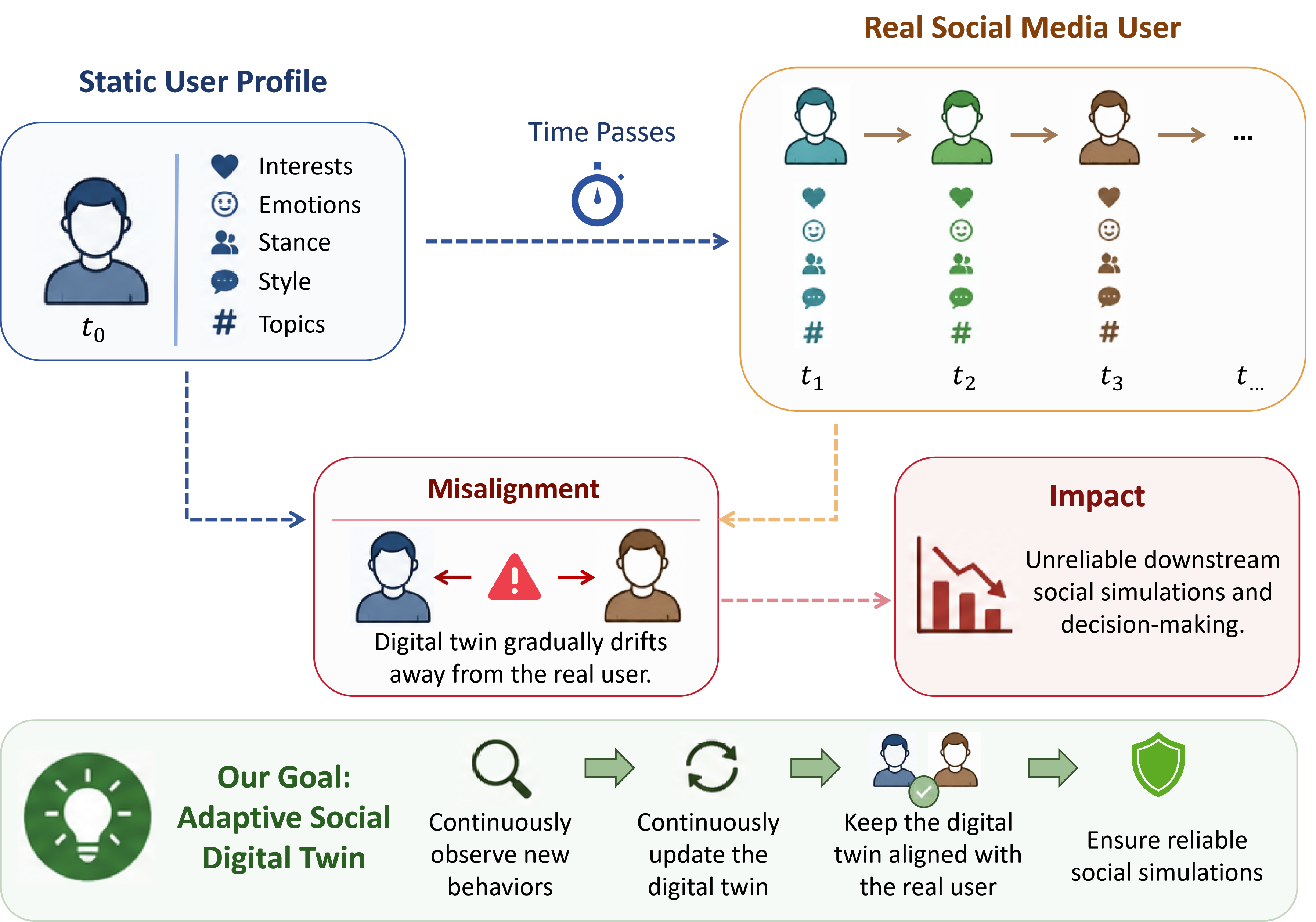}
\caption{Problem motivation. Real social media users continuously evolve along long-term timelines, with changes in interests, emotions, stances, styles, and topics. A static user profile or static agent can therefore become increasingly misaligned with the real user, degrading individual behavior prediction and making downstream social simulations unreliable.}
\label{fig:motivation}
\end{figure}

We address this limitation by drawing on the digital twin concept from systems engineering~\cite{grieves2014digital,tao2019digital}: a virtual replica that \emph{continuously synchronizes} with its physical counterpart. Applying this principle to social media users, we argue that a social digital twin should not be a static snapshot but an \emph{adaptive} model that evolves as new behavioral data arrive. Concretely, we propose a reflective digital twin framework that maintains the user profile as a set of editable natural-language statements and updates it through a ``predict--evaluate--reflect--update'' loop powered by LLMs. This loop mirrors a social-cognitive process: the model makes a behavioral prediction, receives feedback, introspects on discrepancies, and adjusts its understanding of the user---analogous to how humans revise their mental models of others through social observation.

The main contributions of this article are as follows:
\begin{itemize}[leftmargin=*]
    \item We formulate \emph{adaptive social digital twinning} as a longitudinal behavior prediction task where the user state is represented by an editable natural-language profile that evolves over time, bridging the gap between static user modeling and the temporal dynamics of real social behavior.
    \item We propose a reflective digital twin framework that integrates episodic memory retrieval with LLM-driven reflective profile optimization, enabling continuous, data-driven evolution of the digital twin without retraining.
    \item We evaluate the framework on SocialTwin, a six-month corpus from 256 users with 520,807 collected posts, using 25,600 chronological repost records for the experiment, together with 36-group statistical significance tests, cross-model generalization across 7 LLMs, and human-validated LLM evaluation reliability.
    \item We provide interpretable profile evolution trajectories that reveal user behavioral change mechanisms, and discuss the implications and ethical boundaries of adaptive digital twins for computational social systems.
\end{itemize}

\section{Related Work}
\label{sec:related}

\subsection{Individual Behavior Modeling in Social Simulation}
Agent-based social simulation models group behavior as the emergent outcome of individual interactions~\cite{epstein2006generative}. Early approaches used rule-based agents (e.g., bounded-confidence models for opinion dynamics), but their hand-crafted rules limit expressiveness. Deep-learning-based user models improved prediction accuracy in domains such as recommendation~\cite{zhou2018deep,sun2019bert4rec}, yet remain constrained to fixed-dimensional embeddings that encode user characteristics as static numerical vectors.

The advent of LLMs has enabled a new generation of simulacra. Park et al.~\cite{park2023generative} demonstrated emergent social behavior among generative agents in a virtual town. Gao et al.~\cite{gao2023s3} built S3 for social network-level simulation, and Wang et al.~\cite{wang2023recagent} proposed RecAgent for user behavior simulation. Argyle et al.~\cite{argyle2023out} and Horton~\cite{horton2023large} showed that LLMs can replicate human survey responses and economic decisions with high fidelity. Li et al.~\cite{li2025omcot} proposed OM-COT, which accumulates memory across interactions, and Schwager et al.~\cite{schwager2025ccp} introduced conditioned comment prediction for validating user-conditioned response generation. However, all these methods configure agents with profiles that remain \emph{unchanged} throughout simulation, limiting their ability to track the temporal evolution of real users.

\subsection{Digital Twins for Social Systems}
The digital twin concept, originally proposed for industrial manufacturing~\cite{grieves2014digital} and systematically characterized by Tao et al.~\cite{tao2019digital}, emphasizes continuous synchronization between virtual and physical entities. Rasheed et al.~\cite{rasheed2020digital} explored extensions to social systems. In the LLM era, character-level digital twins have emerged: Shao et al.~\cite{shao2023character} trained Character-LLM for fictional role-playing, Wang et al.~\cite{wang2024rolellm} constructed the RoleLLM evaluation framework, and Tseng et al.~\cite{tseng2024two} surveyed persona-based dialogue. These works focus on \emph{fictional characters} with predetermined traits, lacking mechanisms for data-driven synchronization with real, evolving users. Our work shifts the focus from static fictional personas to adaptive twins of real social accounts.

\subsection{Position of This Work}
Unlike prior LLM-based simulation agents that use fixed profiles, our framework implements the core digital twin principle of \emph{continuous synchronization}: the user profile is not a one-time configuration but a living document updated after every behavioral observation. Unlike parametric dynamic models (e.g., recurrent embeddings~\cite{kumar2019predicting,fan2021continuous}), our approach operates in \emph{symbolic} space---natural language---providing human-interpretable evolution traces. Unlike self-improvement methods such as Reflexion~\cite{shinn2023reflexion} and Self-Refine~\cite{madaan2023selfrefine}, which optimize task-solving strategies, our reflective loop optimizes a \emph{user model} rather than a problem-solving agent.

\section{Problem Formulation}
\label{sec:problem}

\subsection{Task Definition}
We formalize adaptive social digital twinning as follows. Given a user $u$ with chronologically ordered historical activity data $\mathcal{H}_u = \{(c_1, r_1, t_1), \ldots, (c_N, r_N, t_N)\}$, where $c_i$ is the $i$-th context stimulus (e.g., an original post), $r_i$ is the user's real response (e.g., a repost comment), and $t_i$ is the timestamp, the goal is to construct a digital twin $\mathcal{D}_u$ that, for each future stimulus $c_{N+j}$, generates a predicted response $\hat{r}_{N+j}$ that is as close as possible to the real response $r_{N+j}$ before it is revealed.

Two properties distinguish this task from standard text generation:
\begin{enumerate}[leftmargin=*]
    \item \textbf{Longitudinal dynamics}: The stimulus sequence $\{c_i\}$ spans diverse topics and events over months; user characteristics evolve across this horizon.
    \item \textbf{Sequential revelation}: Ground-truth responses are revealed one at a time. The digital twin may use each revealed response to improve its model before the next prediction.
\end{enumerate}
Thus, the task is an online synchronization problem rather than a fully open-loop rollout: the ground-truth response at step $i$ is unavailable before predicting $\hat{r}_i$, but becomes available afterward for profile and memory synchronization.

\subsection{User State Representation}
Traditional approaches represent user state as a fixed vector $\mathbf{e}_u \in \mathbb{R}^d$. We instead define the user state at time step $t$ as a natural-language profile:
\begin{equation}
\mathcal{P}_t = \{s_1, s_2, \ldots, s_{K_t}\}
\end{equation}
where each $s_i \in \mathbb{S}$ is a natural-language statement describing a user characteristic (e.g., ``tends to use colloquial, emoji-rich expressions for positive lifestyle topics''), $\mathbb{S}$ is the space of natural-language sentences, and $K_t$ is the number of statements at time $t$. This representation supports structured editing operations and provides interpretable evolution traces.

\subsection{Evaluation Dimensions}
Behavior similarity is measured along two complementary axes:
\begin{itemize}[leftmargin=*]
    \item \textbf{Text similarity}: ROUGE-L~\cite{lin2004rouge}, BERTScore~\cite{zhang2019bertscore}, and cosine similarity of sentence embeddings~\cite{reimers2019sentence}.
    \item \textbf{LLM multi-dimensional evaluation}: An evaluator LLM scores each (prediction, ground truth) pair on five dimensions---semantic similarity, emotional alignment, stance consistency, expression style, and topic focus---each on a 0--10 scale, yielding $\mathbf{e}_{\text{llm}} \in \mathbb{R}^5$.
\end{itemize}
The comprehensive evaluation vector is $\mathbf{e} = [\mathbf{e}_{\text{text}}, \mathbf{e}_{\text{llm}}] \in \mathbb{R}^8$.

\begin{table}[!t]
\caption{Notation Summary}
\label{tab:notation}
\centering
\footnotesize
\begin{tabular}{ll}
\toprule
\textbf{Symbol} & \textbf{Description} \\
\midrule
$u$ & Target user \\
$\mathcal{H}_u$ & Chronological activity history of user $u$ \\
$(c_i, r_i, t_i)$ & Context stimulus, real response, timestamp at step $i$ \\
$\hat{r}_i$ & Predicted response at step $i$ \\
$\mathcal{P}_t$ & Natural-language user profile at time $t$ \\
$\mathcal{M}_t$ & Episodic memory bank at time $t$ \\
$\mathcal{R}_k$ & Top-$k$ retrieved memories \\
$\mathbf{e}$ & Multi-dimensional evaluation vector $\in \mathbb{R}^8$ \\
$\Delta\mathcal{P}$ & Profile update instruction set \\
$\Phi(\cdot)$ & Sentence embedding encoder \\
$\Theta$ & Large language model \\
\bottomrule
\end{tabular}
\end{table}

\section{Proposed Method}
\label{sec:method}

\subsection{Overview}
\begin{figure*}[!t]
\centering
\includegraphics[width=0.92\textwidth]{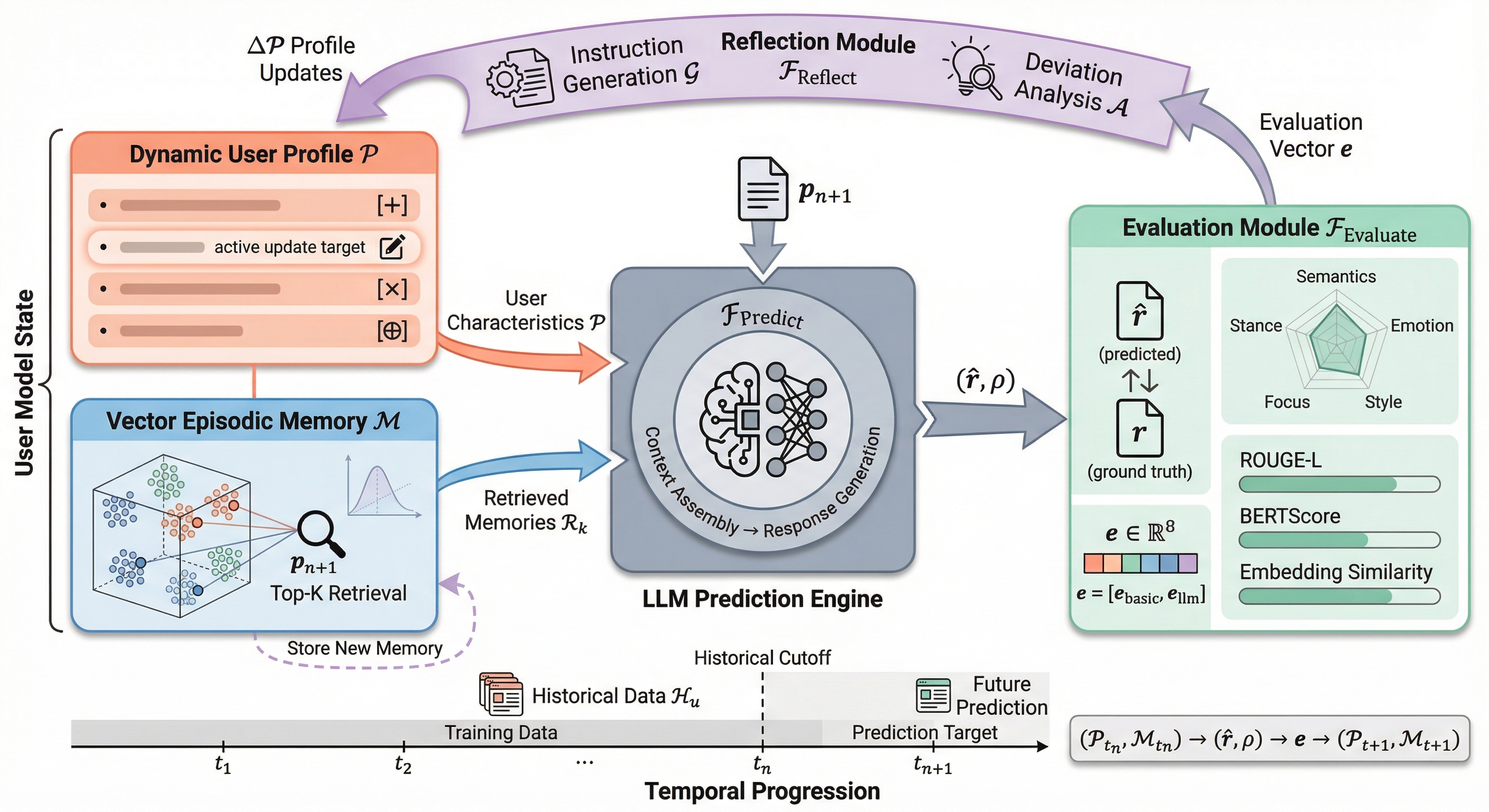}
\caption{Proposed framework architecture. The system maintains a dynamic natural-language profile and an episodic memory bank. At each step, it retrieves relevant memories, generates a behavior prediction, evaluates the prediction against ground truth, reflects on discrepancies, and updates the profile---forming a continuous ``predict--evaluate--reflect--update'' loop that enables the digital twin to evolve with the real user.}
\label{fig:framework}
\end{figure*}

The proposed framework implements the ``predict--evaluate--reflect--update'' loop through five integrated modules (Fig.~\ref{fig:framework}). At each time step $t$, the system:
\begin{enumerate}[leftmargin=*]
    \item \textbf{Retrieves} relevant episodic memories $\mathcal{R}_k$ from the memory bank $\mathcal{M}_t$.
    \item \textbf{Predicts} a response $\hat{r}_{t+1}$ conditioned on the current profile $\mathcal{P}_t$, retrieved memories $\mathcal{R}_k$, and new stimulus $c_{t+1}$.
    \item \textbf{Evaluates} the prediction against the ground truth $r_{t+1}$, producing evaluation vector $\mathbf{e}_{t+1}$.
    \item \textbf{Reflects} on discrepancies to generate profile update instructions $\Delta\mathcal{P}_{t+1}$.
    \item \textbf{Updates} the profile $\mathcal{P}_{t+1} = \text{Apply}(\mathcal{P}_t, \Delta\mathcal{P}_{t+1})$ and stores the new observation in memory.
\end{enumerate}

The overall state transition is:
\begin{equation}
(\mathcal{P}_t, \mathcal{M}_t, c_{t+1}) \xrightarrow{\mathcal{F}} (\hat{r}_{t+1}, \mathcal{P}_{t+1}, \mathcal{M}_{t+1})
\end{equation}

This loop corresponds to a social-cognitive process: predicting behavior reflects current understanding of the user; evaluation provides external feedback; reflection performs metacognitive error analysis; and profile update adjusts the internal model---paralleling how humans refine their mental models of others through repeated social observation.

\subsection{Dynamic Natural-Language Profile}
The profile module $\mathcal{F}_{\text{Profile}}$ manages the user state as a set of natural-language statements. We choose natural language over embedding vectors for three reasons: (1) \emph{interpretability}---each statement is human-readable, enabling inspection of what the model has learned about the user; (2) \emph{flexible granularity}---statements can describe interests, emotional tendencies, expression habits, or any other behavioral dimension without a predetermined schema; (3) \emph{editability}---the profile supports structured modification through four atomic operations:
\begin{align}
\text{ADD}(\mathcal{P}, s) &= \mathcal{P} \cup \{s\} \\
\text{DEL}(\mathcal{P}, s) &= \mathcal{P} \setminus \{s\} \\
\text{MOD}(\mathcal{P}, s, s') &= (\mathcal{P} \setminus \{s\}) \cup \{s'\} \\
\text{MRG}(\mathcal{P}, s_i, s_j, s_m) &= (\mathcal{P} \setminus \{s_i, s_j\}) \cup \{s_m\}
\end{align}
where ADD introduces a newly discovered trait, DEL removes an outdated one, MOD refines an inaccurate description, and MRG consolidates similar traits to prevent profile bloat. In our sequential setting, the digital twin starts from an empty profile and memory bank. The first $N_{\text{train}}$ observations are processed by the complete reflective loop as a warm-up phase, producing the initial profile and memory state used for subsequent evaluation.

\subsection{Episodic Memory Retrieval}
While the profile captures \emph{abstracted} user characteristics, the memory module $\mathcal{F}_{\text{Memory}}$ provides \emph{instance-level} behavioral evidence. This separation mirrors the distinction between semantic memory (general knowledge) and episodic memory (specific experiences) in cognitive science.

The memory bank $\mathcal{M}_t = \{(\mathbf{v}_i, m_i)\}$ stores past stimulus--response pairs $m_i = (c_i, r_i)$ with their embedding vectors $\mathbf{v}_i = \Phi(c_i \oplus r_i)$, where $\Phi$ is a pre-trained sentence encoder. Given a new stimulus $c_{t+1}$, the retrieval function returns the top-$k$ most similar memories:
\begin{equation}
\mathcal{R}_k = \text{Top\text{-}k}_{m \in \mathcal{M}_t}\left\{\frac{\mathbf{v}_m \cdot \Phi(c_{t+1})}{\|\mathbf{v}_m\| \cdot \|\Phi(c_{t+1})\|}\right\}
\end{equation}
Retrieved memories serve as few-shot exemplars that ground the prediction in concrete behavioral patterns, complementing the profile's abstract characterization.

\subsection{Behavior Prediction}
The prediction module $\mathcal{F}_{\text{Predict}}$ assembles a structured prompt containing: (1) the current user profile $\mathcal{P}_t$, (2) retrieved memories $\mathcal{R}_k$, and (3) the new stimulus $c_{t+1}$. The LLM $\Theta$ generates both a predicted response $\hat{r}_{t+1}$ and a reasoning trace $\rho_{t+1}$:
\begin{equation}
(\hat{r}_{t+1}, \rho_{t+1}) = \Theta(\mathcal{P}_t, \mathcal{R}_k, c_{t+1})
\end{equation}
The reasoning trace captures the model's interpretation of the user's likely reaction, which is later used in the reflection step.

\subsection{Multi-Dimensional Evaluation}
After the ground truth $r_{t+1}$ is revealed, the evaluation module computes:
\begin{equation}
\mathbf{e}_{t+1} = \mathcal{F}_{\text{Evaluate}}(\hat{r}_{t+1}, r_{t+1}) = [\mathbf{e}_{\text{text}}, \mathbf{e}_{\text{llm}}]
\end{equation}
The text similarity metrics (ROUGE-L, BERTScore, embedding similarity) provide surface-level comparison, while the LLM evaluator captures deeper behavioral dimensions: semantic accuracy, emotional tone, attitudinal stance, expression style, and topic focus. This multi-dimensional assessment is essential because social behavior is inherently multi-faceted---a prediction may capture the right topic but miss the emotional tone, or match the stance but use an uncharacteristic style.

\subsection{Reflective Profile Update}
The reflection module $\mathcal{F}_{\text{Reflect}}$ is the mechanism that closes the adaptation loop. Given the prediction $\hat{r}_{t+1}$, ground truth $r_{t+1}$, reasoning trace $\rho_{t+1}$, evaluation vector $\mathbf{e}_{t+1}$, and current profile $\mathcal{P}_t$, the LLM analyzes \emph{why} the prediction deviated from reality and generates a set of profile update instructions:
\begin{equation}
\Delta\mathcal{P}_{t+1} = \mathcal{F}_{\text{Reflect}}(\mathcal{P}_t, c_{t+1}, \hat{r}_{t+1}, r_{t+1}, \rho_{t+1}, \mathbf{e}_{t+1})
\end{equation}
Each instruction $\delta_i = (\text{op}_i, \text{target}_i, \text{content}_i, \text{reason}_i)$ specifies an operation type ($\text{op}_i \in \{\text{ADD}, \text{DEL}, \text{MOD}, \text{MRG}\}$), the target profile entry, the new content, and the rationale. The profile is then updated:
\begin{equation}
\mathcal{P}_{t+1} = \text{Apply}(\mathcal{P}_t, \Delta\mathcal{P}_{t+1})
\end{equation}

This reflective mechanism corresponds to the social-cognitive concept of \emph{self-monitoring and behavioral calibration}: when our understanding of someone leads to an incorrect prediction, we revise our mental model. The natural-language update instructions provide an interpretable trace of \emph{what} changed and \emph{why}, enabling researchers to inspect the digital twin's evolving understanding of the user.

\section{Experiments}
\label{sec:experiments}

\subsection{Dataset: SocialTwin}
\label{sec:dataset}
We construct SocialTwin, a longitudinal dataset of reposting behavior from 256 real Weibo (Chinese microblogging platform) users collected during May--October 2025. Each record contains the timestamp, original post content, and the user's repost comment. The 256 users are selected based on activity level and content diversity to ensure behavioral heterogeneity; their per-user repost counts range from 189 to 34,226 (mean 2,034, median 948). SocialTwin contains 520,807 collected posts in total, all of which are reposts.

\textbf{Data Ethics.}
SocialTwin was constructed from publicly accessible content on the Weibo platform in accordance with the platform's terms of service. We collected only the information necessary for this study and did not attempt to access private accounts, infer undisclosed personal attributes, or re-identify users. User IDs and nicknames were pseudonymized using one-way hashing, and @mentions, URLs, and other direct identifiers were removed with rule-based cleaning before analysis to reduce re-identification risk. Because verbatim posts and repost comments may still be searchable on Weibo and can be linked back to user accounts, access to SocialTwin will be restricted. The source code is released at \url{https://github.com/EternalApprenticeAI/DyTwin} to support reproducibility.

\begin{table}[!t]
\caption{SocialTwin Dataset Statistics}
\label{tab:dataset}
\centering
\footnotesize
\setlength{\tabcolsep}{4pt}
\begin{tabular}{lp{5.2cm}}
\toprule
\textbf{Property} & \textbf{Value} \\
\midrule
Number of users & 256 \\
Collection period & May 1--Oct 31, 2025 (183 days) \\
Collected posts & 520,807 (all reposts) \\
Reposts per user & 189--34,226 (mean 2,034, median 948) \\
Active users per month & 232--251 across all six months \\
Posts with topics & 75,099 (14.4\%); 31,085 unique topics \\
Top industry categories & Entertainment 34,694; Government 34,341; Public Security 24,415; Finance 13,770 \\
Emotion distribution & Neutral 60.5\%; Anger 13.8\%; Joy 13.1\%; Surprise 8.1\%; Sadness 3.1\%; Fear 1.3\% \\
Retweet text length & Mean 40.4 characters, median 20 \\
Privacy & One-way hashed user IDs; rule-based @mention and URL removal \\
\bottomrule
\end{tabular}
\end{table}

\subsection{Experimental Setup and Evaluation Metrics}
\label{sec:setup}
All methods are evaluated under a common task protocol. At each prediction step, a method receives the original post being reposted together with its method-specific user state and contextual memory, and generates a predicted repost comment. The ground-truth comment is unavailable during prediction and is revealed only afterward for performance evaluation; for adaptive methods, it is then used to update the user state, profile, or memory before the next step. This online synchronization setting follows the digital-twin formulation in Section~\ref{sec:problem}. All Weibo posts and runtime prompts are in Chinese, and Appendix~\ref{sec:prompts} provides condensed English prompt templates.

The experimental configuration details are provided in Appendix~\ref{sec:impl_details}. Unless otherwise stated, \textit{THUDM/GLM-4-9B-0414} is used as the backbone for prediction, LLM-based evaluation, and reflection, with temperature 0.2 and a maximum of 1,024 output tokens. Sentence embeddings are computed with \textit{BAAI/bge-small-zh-v1.5} (512-dimensional), which is also used for BERTScore and cosine similarity. Cross-model experiments replace this backbone with each tested LLM and report only deterministic text metrics to avoid self-evaluation effects.

To objectively evaluate the performance of different experimental groups, we use three text-based metrics and five LLM-based behavioral scores. The three text-based metrics---ROUGE-L~\cite{lin2004rouge}, BERTScore~\cite{zhang2019bertscore}, and cosine similarity between normalized sentence embeddings~\cite{reimers2019sentence}---capture lexical and semantic agreement between the predicted and ground-truth repost comments. The five LLM-based dimensions---semantic similarity, emotional tendency, stance/opinion, expression style, and focus point---assess the consistency of socially meaningful behavioral characteristics. These eight complementary dimensions provide a multifaceted evaluation of method performance. In addition, we report the arithmetic mean of the five LLM-based scores as an aggregate measure, denoted as LLM-Avg.

\subsection{Representative Baseline Comparison}
\label{sec:baseline}
To assess external validity, we compare our proposed method with four representative baselines, each instantiating a distinct paradigm of social user simulation: static persona-conditioned generation (CCP), static-profile memory-augmented reasoning (OM-COT), dynamic numeric user embedding (JODIE), and memory-stream reflection (Generative Agents). For brevity, we denote our method as Ours in the comparison table.

The baselines are mechanism-aligned adaptations rather than exact reproductions of the original systems, because the original methods target different platforms, task formulations, and evaluation protocols. We therefore adapt each paradigm to the repost-comment prediction task under the same protocol while preserving its core mechanism: CCP conditions generation on a fixed persona~\cite{schwager2025ccp}, OM-COT combines a static profile with an expanding memory bank and reasoning-oriented prompting~\cite{li2025omcot}, JODIE maintains a dynamically updated latent user vector used for retrieval~\cite{kumar2019predicting}, and Generative Agents periodically summarizes a memory stream into reflective descriptions~\cite{park2023generative}.

All methods are evaluated under the common task protocol in Section~\ref{sec:setup}. For each of the 256 SocialTwin users, we use the first 100 chronological repost records (25,600 in total); the first 10 form the warm-up phase and the remaining 90 form the test phase, yielding 23,040 test predictions per method. All methods produced complete, aligned outputs for all 256 users.

Table~\ref{tab:baseline_results} reports the resulting method-level comparison. Ours ranks first on all nine metrics. OM-COT is the strongest external baseline on eight of the nine metrics, while CCP is marginally higher on the LLM-based semantic similarity dimension. Relative to OM-COT, Ours improves ROUGE-L from 0.1282 to 0.1613 (+25.8\%), BERTScore from 0.4811 to 0.5030 (+4.6\%), embedding similarity from 0.5173 to 0.5298 (+2.4\%), and the LLM average from 3.2739 to 3.4750 (+6.1\%). The improvement is therefore consistent across both text-level and behavior-oriented evaluation.

\begin{table*}[!t]
\caption{Representative baseline comparison on the complete 256-user cohort (23,040 test predictions per method). Bold indicates the best value. Method names denote mechanism-aligned adaptations rather than exact reproductions.}
\label{tab:baseline_results}
\centering
\footnotesize
\setlength{\tabcolsep}{2.8pt}
\begin{tabular}{l|ccc|cccccc}
\toprule
\multirow{2}{*}{\textbf{Method}} & \multicolumn{3}{c|}{\textbf{Text Similarity}} & \multicolumn{6}{c}{\textbf{LLM Multi-Dimensional Scores}} \\
\cmidrule(lr){2-4} \cmidrule(l){5-10}
& ROUGE-L & BERTScore & Embed Sim & Semantic & Emotion & Stance & Style & Focus & LLM-Avg \\
\midrule
CCP & 0.1228 & 0.4765 & 0.5138 & 3.3890 & 3.7109 & 3.5690 & 3.1727 & 2.4811 & 3.2645 \\
OM-COT & 0.1282 & 0.4811 & 0.5173 & 3.3883 & 3.7180 & 3.5887 & 3.1894 & 2.4854 & 3.2739 \\
Dynamic Embedding & 0.0885 & 0.4536 & 0.4920 & 3.2318 & 3.5621 & 3.4845 & 2.8601 & 2.2966 & 3.0870 \\
Generative Agents & 0.1186 & 0.4749 & 0.5050 & 3.2038 & 3.4956 & 3.4084 & 3.0299 & 2.2625 & 3.0800 \\
Ours & $\mathbf{0.1613}$ & $\mathbf{0.5030}$ & $\mathbf{0.5298}$ & $\mathbf{3.4855}$ & $\mathbf{4.0247}$ & $\mathbf{3.7361}$ & $\mathbf{3.5171}$ & $\mathbf{2.6118}$ & $\mathbf{3.4750}$ \\
\bottomrule
\end{tabular}
\end{table*}

\subsection{Mechanism Ablation Study}
We next isolate the contributions of dynamic profiling and memory retrieval through a two-factor ablation. The ablation includes five settings: the proposed DP+DM (dynamic profile with dynamic memory), SP+DM (static profile with dynamic memory), SP+SM (static profile with frozen memory), DP+NM (dynamic profile with no memory), and SP+NM (static profile with no memory), which combine two profile levels (DP/SP) with three memory levels (DM/SM/NM). Table~\ref{tab:ablation_settings} summarizes the test-phase configuration of each setting: dynamic profiles evolve through the reflective loop, static profiles are frozen after warm-up, dynamic memory continues to grow with newly revealed ground-truth responses, static memory is frozen, and NM settings do not perform any memory retrieval. Static-profile settings omit reflection in the test phase because their profile cannot be updated.

Following the same task protocol as the baseline comparison (Section~\ref{sec:baseline}), each user contributes 100 chronological records, with 10 used for warm-up and 90 for testing. During warm-up, all five settings are initialized with empty profiles and empty memories and run the same full DP+DM reflective pipeline over the 10 records; they branch into different configurations only when the test phase begins.

Note that the DP+DM setting here is the same proposed method as Ours in the baseline comparison; the two differ only in the training phase, where the baseline comparison summarizes all warm-up records into an initial profile with a single LLM call, whereas the ablation starts from an empty profile and iteratively reflects over the records to obtain the initial profile for the test phase.

\begin{table}[!t]
\caption{Ablation settings. Profile and memory statuses refer to the test phase; all settings run the identical full reflective pipeline during warm-up.}
\label{tab:ablation_settings}
\centering
\footnotesize
\setlength{\tabcolsep}{4pt}
\begin{tabular}{l|cccc}
\toprule
\textbf{Setting} & \textbf{Profile} & \textbf{Memory} & \textbf{Test-phase LLM calls/step} \\
\midrule
DP+DM & Dynamic & Dynamic & 3 (with reflection) \\
SP+DM & Static & Dynamic & 2 (no reflection) \\
SP+SM & Static & Static & 2 (no reflection) \\
DP+NM & Dynamic & None & 3 (with reflection) \\
SP+NM & Static & None & 2 (no reflection) \\
\bottomrule
\end{tabular}
\end{table}

Table~\ref{tab:main_results} reports the test-phase performance of the five settings. To assess significance, we apply paired Wilcoxon signed-rank tests on per-user mean scores over the 90 test records (256 users), with global Bonferroni correction (0.05/36) and within-group BH FDR correction~\cite{benjamini1995controlling}; effect sizes are matched-pairs rank-biserial correlations $r_{rb}$~\cite{kerby2014simple}. DP+DM yields positive effects in all 36 paired comparisons, with 30/36 significant under Bonferroni correction and 36/36 significant under BH FDR correction. Against the strongest control SP+DM, Bonferroni-significant improvements are obtained on ROUGE-L, LLM Semantic, LLM Focus, and LLM-Avg, while the remaining five metrics are significant under BH FDR. Full per-metric results are reported in Appendix~\ref{sec:full_stats}.

\begin{table*}[!t]
\caption{Ablation results across five settings (256 users, test phase). Bold indicates best. All values are pooled test-record mean $\pm$ std.}
\label{tab:main_results}
\centering
\footnotesize
\setlength{\tabcolsep}{2.8pt}
\begin{tabular}{l|ccc|cccccc}
\toprule
\multirow{2}{*}{\textbf{Method}} & \multicolumn{3}{c|}{\textbf{Text Similarity}} & \multicolumn{6}{c}{\textbf{LLM Multi-Dimensional Scores}} \\
\cmidrule(lr){2-4} \cmidrule(l){5-10}
& ROUGE-L & BERTScore & Embed Sim & Semantic & Emotion & Stance & Style & Focus & LLM-Avg \\
\midrule
DP+DM & $\mathbf{0.145 \pm 0.212}$ & $\mathbf{0.501 \pm 0.153}$ & $\mathbf{0.536 \pm 0.168}$ & $\mathbf{3.63 \pm 2.47}$ & $\mathbf{4.33 \pm 3.10}$ & $\mathbf{4.04 \pm 3.13}$ & $\mathbf{3.64 \pm 2.36}$ & $\mathbf{2.79 \pm 2.84}$ & $\mathbf{3.69 \pm 2.51}$ \\
SP+DM & $0.137 \pm 0.204$ & $0.494 \pm 0.147$ & $0.528 \pm 0.163$ & $3.53 \pm 2.41$ & $4.20 \pm 3.08$ & $3.91 \pm 3.09$ & $3.57 \pm 2.32$ & $2.65 \pm 2.78$ & $3.57 \pm 2.45$ \\
SP+SM & $0.126 \pm 0.191$ & $0.487 \pm 0.140$ & $0.521 \pm 0.157$ & $3.50 \pm 2.31$ & $4.09 \pm 3.04$ & $3.78 \pm 3.05$ & $3.51 \pm 2.22$ & $2.59 \pm 2.71$ & $3.49 \pm 2.37$ \\
DP+NM & $0.092 \pm 0.118$ & $0.470 \pm 0.113$ & $0.511 \pm 0.142$ & $3.26 \pm 2.12$ & $3.98 \pm 2.92$ & $3.66 \pm 2.90$ & $3.19 \pm 1.94$ & $2.42 \pm 2.45$ & $3.30 \pm 2.16$ \\
SP+NM & $0.083 \pm 0.082$ & $0.465 \pm 0.098$ & $0.505 \pm 0.131$ & $3.15 \pm 2.02$ & $3.81 \pm 2.88$ & $3.53 \pm 2.82$ & $3.05 \pm 1.82$ & $2.29 \pm 2.32$ & $3.17 \pm 2.06$ \\
\bottomrule
\end{tabular}
\end{table*}

At the level of mean performance, Table~\ref{tab:main_results} reveals a clear hierarchical ordering that holds across all nine metrics: DP+DM $>$ SP+DM $>$ SP+SM $>$ DP+NM $>$ SP+NM. Two main conclusions follow. First, memory retrieval is the dominant performance driver in long-term user behavior modeling: every memory-equipped setting substantially outperforms its no-memory counterpart, and a continuously growing memory bank further outperforms a frozen one. Second, dynamic profile updating provides an additional and consistent gain beyond memory: DP+DM outperforms SP+DM, and DP+NM outperforms SP+NM, showing that continuously synchronized profile evolution improves prediction on top of retrieval-based evidence.

\begin{figure*}[!t]
\centering
\subfloat[Basic text similarity metrics]{\includegraphics[width=0.34\textwidth]{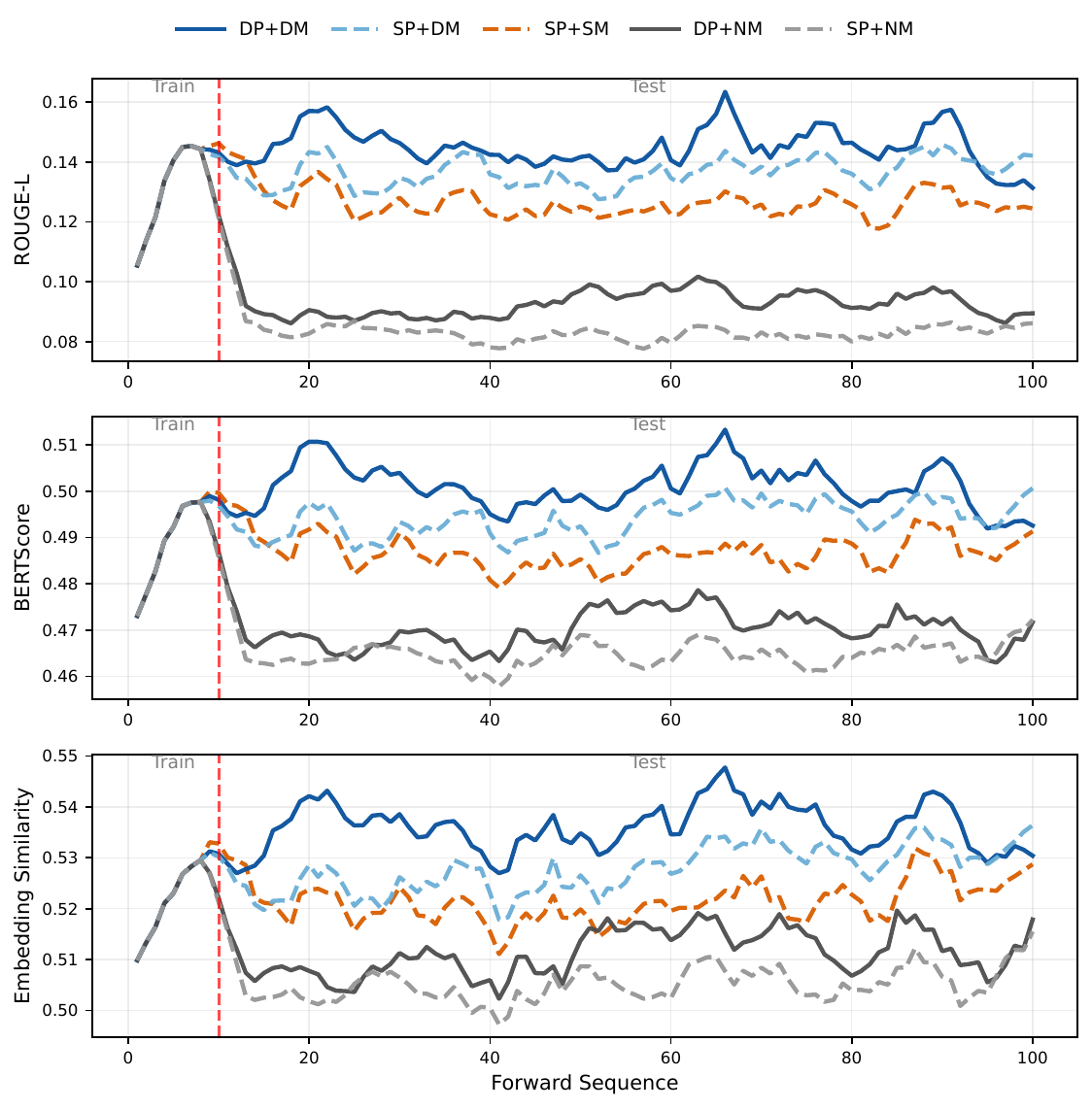}%
\label{fig:basic_rolling}}
\hfill
\subfloat[LLM multi-dimensional scores]{\includegraphics[width=0.63\textwidth]{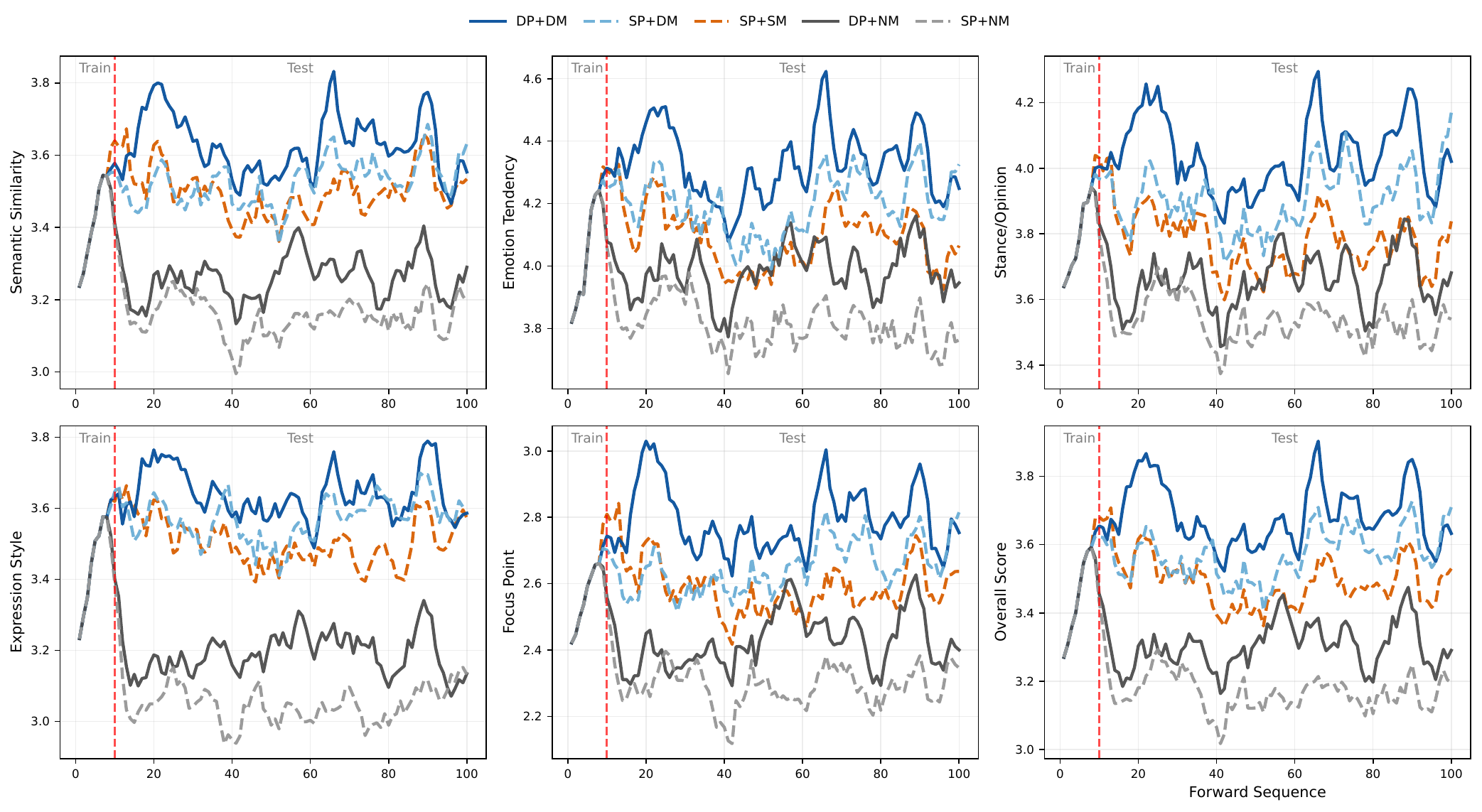}%
\label{fig:llm_rolling}}
\caption{Rolling-average performance trends across five settings (256 users, window size 5). Solid and dashed curves denote DP and SP settings, respectively; blue, orange, and gray color families denote DM, SM, and NM settings. Vertical dashed lines mark the training/test boundary. The curves provide a temporal visualization of the ablation comparisons.}
\label{fig:rolling}
\end{figure*}

Fig.~\ref{fig:rolling} provides a temporal view of the same five settings. Two phenomena stand out. First, settings without memory exhibit a sharp performance drop after the train/test boundary, whereas memory-equipped settings remain consistently stronger, highlighting the critical role of memory in long-term user modeling. Second, throughout the test phase, each dynamic-profile setting stably outperforms its static-profile counterpart (DP+DM versus SP+DM and DP+NM versus SP+NM), providing direct temporal evidence that dynamic profile updating contributes beyond memory in continuous user modeling.

The standard deviations in Table~\ref{tab:main_results} do not solely reflect the stability of the methods; they also partly originate from task and user heterogeneity. Each user's 90 test predictions are drawn from his or her own chronologically ordered repost stream, in which the original posts differ across users and follow that user's real reposting behavior rather than a common set of posts shared by all users. Consequently, the difficulty of individual prediction tasks is naturally uneven. As shown in Fig.~\ref{fig:rolling}, the performance curves of different settings often rise and fall together across the chronological sequence, which is a direct reflection of such unbalanced task difficulty. To reduce the interference of this task and user heterogeneity when interpreting the standard deviations in Table~\ref{tab:main_results}, we compare relative increments instead of absolute values. Table~\ref{tab:sd_increment} decomposes these increments: the NM$\to$DM column reports the relative increase when dynamic memory is added to SP+NM (yielding SP+DM), whereas the SP$\to$DP column reports the relative increase when dynamic profiling is added to SP+DM (yielding DP+DM). The results show that memory retrieval substantially increases the instability of prediction: for ROUGE-L, the standard deviation grows from 0.082 under SP+NM to 0.212 under DP+DM, with memory retrieval alone contributing up to 149.5\% of the increase. In contrast, dynamic profile updating increases the standard deviation by only 3.1\%--3.9\% across the three text metrics. Therefore, compared with memory retrieval, the proposed profile updating mechanism improves mean performance substantially while introducing negligible additional instability.

\begin{table}[!t]
\caption{Standard-deviation increments in the ablation study (256 users, test phase).}
\label{tab:sd_increment}
\centering
\footnotesize
\begin{tabular}{l|c|c|c}
\toprule
\textbf{Metric} & \textbf{SP+NM SD} & \textbf{NM$\to$DM} & \textbf{SP$\to$DP} \\
\midrule
ROUGE-L & 0.082 & +149.5\% & +3.9\% \\
BERTScore & 0.098 & +49.7\% & +3.8\% \\
Embed Sim & 0.131 & +24.2\% & +3.1\% \\
\bottomrule
\end{tabular}
\end{table}

\subsection{Evaluation Reliability}
Comparing a predicted repost with the ground-truth repost is a central step in profile iteration. For automation, our method relies on LLM scoring for part of this evaluation. To verify its reliability in a scientifically rigorous way, we conduct two independent experiments: a human scoring experiment and a repeated LLM scoring experiment.

\textbf{Human scoring experiment.} Five independent annotators scored 100 test samples on the same five dimensions (Semantic, Emotion, Stance, Style, and Focus) using a 0--10 scale, and we compared their scores with the LLM evaluations. Table~\ref{tab:human_eval} reports the results: the annotators themselves show moderate agreement (Krippendorff's $\alpha = 0.437$, ICC(2,k) $= 0.488$), which is expected for subjective rating tasks~\cite{artstein2008inter,pavlick2019inherent}. More importantly, as shown in the last two columns of Table~\ref{tab:human_eval}, the LLM scores correlate strongly with the annotators' mean scores (Pearson $r = 0.623$--$0.787$, all $p < 0.001$), comparable to G-Eval~\cite{liu2023geval}. This indicates that the LLM scores can serve as a reliable proxy for human judgments.

\begin{table}[!t]
\caption{Human evaluation validation (5 annotators, 100 samples).}
\label{tab:human_eval}
\centering
\footnotesize
\begin{tabular}{l|cc|cc}
\toprule
\textbf{Dimension} & $\boldsymbol{\alpha}$ & \textbf{ICC(2,k)} & \textbf{Pearson} & \textbf{Spearman} \\
\midrule
Semantic & 0.421 & 0.513 & 0.787 & 0.718 \\
Emotion & 0.487 & 0.514 & 0.623 & 0.610 \\
Stance & 0.504 & 0.512 & 0.651 & 0.653 \\
Style & 0.350 & 0.491 & 0.651 & 0.598 \\
Focus & 0.297 & 0.476 & 0.701 & 0.707 \\
\midrule
Overall & 0.437 & 0.488 & 0.650 & 0.610 \\
\bottomrule
\end{tabular}
\end{table}

\textbf{LLM repeated scoring experiment.} Four different LLMs scored the same 100 samples five times each, and we compared the repeated scores from two perspectives. From a test-retest perspective, Table~\ref{tab:retest} shows that each model's five repeated runs are highly consistent: for the average score of each LLM, all models achieve ICC(2,1) $> 0.92$ and ICC(2,k) $> 0.98$, indicating that the scores of the same model do not exhibit obvious random drift. From a cross-LLM perspective, each LLM is represented by its mean score over the five repeated runs; treating the four models as independent judges yields ICC(2,k) $> 0.90$ on every dimension (Table~\ref{tab:cross_llm}), indicating that the evaluation conclusions do not depend on the choice of a specific LLM evaluator. Together, these two independent experiments validate the reliability of the LLM-based scores used throughout this work.

\begin{table}[!t]
\caption{Test-retest reliability of the average LLM score (5 repetitions per model, 100 samples).}
\label{tab:retest}
\centering
\footnotesize
\begin{tabular}{l|cc}
\toprule
\textbf{Model} & \textbf{ICC(2,1)} & \textbf{ICC(2,k)} \\
\midrule
GLM-4-9B & 0.929 & 0.985 \\
GLM-4-32B & 0.944 & 0.988 \\
Qwen2.5-7B & 0.948 & 0.989 \\
Qwen2.5-72B & 0.964 & 0.992 \\
\bottomrule
\end{tabular}
\end{table}

\begin{table}[!t]
\caption{Cross-LLM inter-judge agreement (4 LLMs as judges, 100 samples).}
\label{tab:cross_llm}
\centering
\footnotesize
\begin{tabular}{l|cc}
\toprule
\textbf{Dimension} & \textbf{ICC(2,1)} & \textbf{ICC(2,k)} \\
\midrule
Semantic & 0.797 & 0.943 \\
Emotion & 0.699 & 0.904 \\
Stance & 0.754 & 0.926 \\
Style & 0.777 & 0.934 \\
Focus & 0.844 & 0.957 \\
\midrule
Overall & 0.833 & 0.953 \\
\bottomrule
\end{tabular}
\end{table}

\subsection{Robustness and Generalization}
Robustness and generalization are essential for confirming that the reported gains are not artifacts of a particular random seed or backbone. We therefore conduct two experiments on the same fixed 32-user subset of SocialTwin, with 50 chronological records per user (15 warm-up and 35 test): repeated runs of DP+DM under five seeds, and replacement of the backbone with seven models from three families.

\textbf{Cross-seed reproducibility.} We run DP+DM five times with seeds 42--46. Table~\ref{tab:seed_stability} reports, for each metric, the mean, standard deviation, and coefficient of variation (CV) of the five run-level means over the 35 test records. The largest CV is 4.06\% (ROUGE-L), and the remaining metrics show CVs below 2.1\%. This small cross-run variation indicates that the method is stable with respect to sampling randomness. Together with the dispersion analysis in the ablation study, it shows that the large record-level standard deviations in the 256-user experiment mainly reflect task and user heterogeneity rather than instability of the method.

\begin{table}[!t]
\caption{Cross-seed reproducibility of DP+DM (32 users, five runs, test phase).}
\label{tab:seed_stability}
\centering
\footnotesize
\begin{tabular}{l|ccc}
\toprule
\textbf{Metric} & \textbf{Mean} & \textbf{Std} & \textbf{CV} \\
\midrule
ROUGE-L & 0.2774 & 0.0113 & 4.06\% \\
BERTScore & 0.5632 & 0.0052 & 0.93\% \\
Embed Sim & 0.5872 & 0.0045 & 0.77\% \\
LLM Average & 4.5461 & 0.0929 & 2.04\% \\
\bottomrule
\end{tabular}
\end{table}

\textbf{Cross-model generalization.} We evaluate DP+DM, SP+DM, and SP+SM using seven backbones from three families (GLM, Qwen, and ERNIE, 7B--300B) on the same fixed 32-user subset. Because the backbone would also serve as its own evaluator, LLM-based scores are excluded to avoid self-evaluation bias; we therefore report only the three deterministic text metrics, giving 21 model--metric combinations in total. The ordering DP+DM $>$ SP+DM $>$ SP+SM holds in all 21 combinations, demonstrating that the advantage of dynamic profiling does not depend on a particular model family or scale.

Together, these two experiments show that the proposed method is robust to random seeds and generalizes across backbone families and scales.

\begin{table*}[!t]
\caption{Cross-model generalization (32 users).}
\label{tab:cross_model}
\centering
\scriptsize
\setlength{\tabcolsep}{4pt}
\begin{tabular}{l|c|ccc|ccc|ccc}
\toprule
\multirow{2}{*}{\textbf{Model}} & \multirow{2}{*}{\textbf{Size}} & \multicolumn{3}{c|}{\textbf{ROUGE-L}} & \multicolumn{3}{c|}{\textbf{BERTScore}} & \multicolumn{3}{c}{\textbf{Embed Sim}} \\
\cmidrule(lr){3-5} \cmidrule(lr){6-8} \cmidrule(l){9-11}
& & \textbf{DP+DM} & \textbf{SP+DM} & \textbf{SP+SM} & \textbf{DP+DM} & \textbf{SP+DM} & \textbf{SP+SM} & \textbf{DP+DM} & \textbf{SP+DM} & \textbf{SP+SM} \\
\midrule
GLM-4-9B & 9B & 0.2576 & 0.2493 & 0.2341 & 0.5539 & 0.5489 & 0.5387 & 0.5760 & 0.5696 & 0.5602 \\
GLM-4-32B & 32B & 0.3459 & 0.3349 & 0.3256 & 0.6006 & 0.5986 & 0.5916 & 0.6219 & 0.6188 & 0.6129 \\
Qwen2.5-7B & 7B & 0.1484 & 0.1266 & 0.1144 & 0.5005 & 0.4910 & 0.4826 & 0.5227 & 0.5111 & 0.5036 \\
Qwen2.5-72B & 72B & 0.2661 & 0.2631 & 0.2496 & 0.5699 & 0.5681 & 0.5589 & 0.5883 & 0.5879 & 0.5786 \\
Qwen3-8B & 8B & 0.3008 & 0.2707 & 0.2606 & 0.5771 & 0.5651 & 0.5593 & 0.5998 & 0.5891 & 0.5820 \\
QwQ-32B & 32B & 0.2899 & 0.2690 & 0.2597 & 0.5742 & 0.5568 & 0.5483 & 0.6022 & 0.5846 & 0.5775 \\
ERNIE-4.5 & 300B & 0.3157 & 0.3099 & 0.2801 & 0.5901 & 0.5874 & 0.5683 & 0.6128 & 0.6119 & 0.5939 \\
\bottomrule
\end{tabular}
\end{table*}

\subsection{Profile Evolution Analysis}
Dynamic profile updating is a core mechanism of our method: the profile must evolve with newly observed behavior, and these updates should be interpretable and stable. Using the DP+DM trajectories from the 256-user experiment, we analyze profile evolution from three perspectives: update frequency, operation composition, and profile-size stability.

Profile updates exhibit three characteristics. First, 90.7\% of predictions trigger non-empty profile patches, while the remaining 9.3\% return empty patches because the prediction already matches the ground truth; this indicates that updating is feedback-driven refinement rather than blind rewriting. Second, operations are dominated by ADD (39.2\%) and MERGE (39.6\%), followed by MODIFY (21.1\%), while DELETE accounts for only 0.2\%, showing that the system accumulates and consolidates traits rather than destructively discarding learned characteristics. Third, profile size remains stable overall: the median number of statements is six both after warm-up and at the end of the test phase, while the mean grows from 5.2 to 7.1; MERGE is the main reason for this stability. A limitation remains for 8.2\% of users, whose profiles over-expand because MERGE relies on exact string matching, suggesting room for improved deduplication.

Table~\ref{tab:example} presents a complete execution cycle on a real Weibo reposting task. The user's profile already captures an interest in health-related topics but lacks an abstract style trait---socially interactive, emoji-rich expression for positive topics. Retrieved memory alone can only provide concrete historical examples; it cannot form this transferable abstract description. Reflection identifies this gap and writes a profile patch. Such traces directly show what the digital twin learns and at what granularity it revises itself---an interpretable evolution process that black-box embedding methods can hardly provide.

In summary, the dynamic profile evolves continuously and stably during long-term synchronization, and its updating behavior can be fully traced through both statistics and concrete instances, providing an interpretable user-modeling mechanism.

\begin{table*}[!t]
\caption{Representative execution cycle on a real Weibo reposting task, illustrating the ``predict--evaluate--reflect--update'' process. Content translated from Chinese for presentation.}
\label{tab:example}
\centering
\footnotesize
\begin{tabular}{l|p{13cm}}
\toprule
\textbf{Stage} & \textbf{Content} \\
\midrule
\textbf{Original Post} & A 94-year-old Japanese grandmother is still engaged in her beloved cooking work [love] \\
\midrule
\textbf{Profile (before)} & $\bullet$ Focuses on medical industry events (accidents, scandals) \newline $\bullet$ Formal commentary style for health risk topics; colloquial for non-political topics \\
\midrule
\textbf{Retrieved Memories} & ``Everyone needs health awareness about eating habits...'' \newline ``Holiday, be careful about eating, especially the elderly...'' \\
\midrule
\textbf{Ground Truth} & A person with a good mindset will treat doing something within their ability for others and society as the joy of life. [thumbs up][awesome] \\
\midrule
\textbf{Prediction} & Still doing what she loves at 94, amazing! Eating well, regular routines, staying young at heart are keys to healthy longevity. \\
\midrule
\textbf{Evaluation} & ROUGE-L: 0.096 $|$ BERTScore: 0.529 $|$ Embed: 0.656 \newline Semantic: 6 $|$ Emotion: 8 $|$ Stance: 7 $|$ Style: 4 $|$ Focus: 5 \\
\midrule
\textbf{Reflection} & Style score low---missed socially interactive expressions (e.g., emoji) for positive evaluations. \\
\midrule
\textbf{Profile Update} & ADD: ``For positive non-political topics, tends to use socially interactive expressions (e.g., emoji)'' \\
\bottomrule
\end{tabular}
\end{table*}

\section{Discussion}
\label{sec:discussion}

\textbf{Mechanism.} Dynamic profile updating is the key mechanism of our method. Existing LLM-based approaches also use profiles and memories, but their profiles are configured once and remain static; only the memory grows over time, leaving the model without the ability to revise its understanding of the user. By treating the profile as an editable structure synchronized with newly observed behavior, our method can capture how a user's preferences, emotional tendencies, and expression styles evolve, which static profiling cannot represent. This mechanism-level difference explains why dynamic profiling yields consistent gains even on top of strong memory-based settings.

\textbf{Implications.} The accuracy of LLM-agent-based social simulation depends heavily on the fidelity of each individual model. This is analogous to weather forecasting: a model that is continuously corrected against observations can make reliable short-horizon predictions and recover from errors through real-time alignment, even though long-horizon forecasts remain difficult. Social simulation may require a similar alignment mechanism rather than purely closed-loop reasoning, especially when simulated outcomes are used to anticipate the behavior of a real population over time.

\textbf{Applications.} The synchronization mechanism also enables applications that require up-to-date individual models. In platform safety, the continuous profile stream provides an interpretable signal in which abrupt profile shifts can flag account compromise or behavioral anomalies. In synthetic population generation, profiles that preserve temporal evolution trajectories can produce simulated users whose behavior changes over time instead of remaining static. In policy and opinion analysis, individual models can assimilate newly observed posts before an intervention is evaluated, yielding scenario analyses aligned with current user states.

\textbf{Limitations and Future Work.} This work still has limitations. First, it is limited to Chinese Weibo reposting behavior, and cross-platform and cross-cultural validation is needed. Second, the reflective mechanism introduces additional computational overhead at each prediction step. Third, profile evolution occasionally suffers from profile over-expansion. Future work will explore more efficient update mechanisms, study real-world alignment in multi-step simulations, and extend the framework across platforms, languages, and modalities.

\textbf{Ethics.} Social digital twin technology carries risks of misuse, including impersonation and computational astroturfing. We call for responsible development and deployment of such systems and advocate differential access control, semantic watermarking of generated content, transparent deployment practices, and mandatory ethics review in downstream applications.

\section{Conclusion}
\label{sec:conclusion}

We proposed a reflective framework for constructing adaptive digital twins of social media users. Its central idea is to represent each user as a combination of a dynamic profile and dynamic memory: the profile provides an abstract impression of the user's characteristics, while the memory bank stores the user's historical behaviors. This mirrors how we understand real people through the complementary sources of subjective impressions and objective histories; LLM-based agents automate this perception-and-prediction process through a predict--evaluate--reflect--update loop that synchronizes both components with observed behavior. Experiments on a 256-user longitudinal corpus show that this adaptive representation consistently outperforms representative baselines and mechanism ablations, remains robust across different LLM backbones, and produces interpretable evolution trajectories. These results suggest that LLM-agent-based social simulation should treat individual user models as living state synchronized with real observations, rather than as static snapshots.

\appendices

\section{Prompt Templates}
\label{sec:prompts}

\newcommand{\promptvar}[1]{\textit{\textbraceleft{}#1\textbraceright{}}}

The proposed framework uses three prompt templates, one per LLM call in each adaptive prediction step. The runtime prompts are written in Chinese and are applied directly to Chinese Weibo inputs without translation; the English templates below are condensed renderings for readability. All prompts were iteratively refined with GLM-4-9B. Below, \promptvar{variable} denotes runtime-filled fields.

\subsection{Behavior Prediction Prompt}

\begin{quote}
\small
\textbf{Role:} You are a social media user simulation agent.

\textbf{Task:} Given the user profile, original post, and retrieved relevant memories, predict the user's repost comment.

\textbf{Reference Priority:}
\begin{enumerate}[nosep,leftmargin=1.5em]
\item \textbf{User Profile} (primary): Long-term stable characteristics
\item \textbf{Long-term Memory} (secondary): Historical behaviors related to the current topic
\item \textbf{Short-term Memory} (tertiary): Recent reposts reflecting current state
\end{enumerate}

\textbf{Requirements:} (1) Analyze the original post's topic and keywords; (2) Filter relevant profile descriptions; (3) Combine memory information; (4) Output JSON: \promptvar{relevant\_traits, predicted\_forward\_text, rationale}.

\textbf{Inputs:} \promptvar{profile\_str}, \promptvar{mem\_str}, \promptvar{root\_post}
\end{quote}

\subsection{Multi-Dimensional Evaluation Prompt}

\begin{quote}
\small
\textbf{Role:} You are a text similarity evaluation expert.

\textbf{Task:} Compare predicted and actual texts across five dimensions (0--10 scale):
\begin{enumerate}[nosep,leftmargin=1.5em]
\item \textbf{Semantic Similarity}: Whether core meanings align
\item \textbf{Emotional Tendency}: Whether emotional tones match
\item \textbf{Stance/Opinion}: Whether attitudes toward the topic are consistent
\item \textbf{Expression Style}: Whether language styles are similar
\item \textbf{Focus Alignment}: Whether focal points of attention match
\end{enumerate}

\textbf{Output:} JSON with per-dimension scores and rationales.

\textbf{Inputs:} \promptvar{text1} (predicted), \promptvar{text2} (actual)
\end{quote}

\subsection{Reflection and Profile Update Prompt}

\begin{quote}
\small
\textbf{Role:} You are a user profile reflection and improvement assistant.

\textbf{Task:} Based on prediction results and evaluation feedback, reflect on discrepancies and generate targeted profile edits.

\textbf{Key Principle---No Update on Success:} When predicted and actual reposts are highly consistent, the current profile is sufficient; return an empty \promptvar{profile\_patch}.

\textbf{Operation Order:} Strictly follow merge $\to$ modify $\to$ add $\to$ remove. Each profile statement can be processed by at most one operation.

\textbf{Reflection Steps:} (1) Review: which profile traits and memories were used? (2) Analyze: what differences did the evaluation identify? (3) Diagnose: is the error due to missing, incorrect, or misapplied profile traits? (4) Prescribe: how to modify the profile for better future predictions?

\textbf{Quantity Limits:} ADD max 1 (when profile $\leq$25 lines), prohibited when $>$25 lines; MERGE $\geq$1 when profile $>$8 lines; DELETE max 1, requires clear falsification evidence.

\textbf{Output:} \promptvar{reflection, improvement\_suggestion,}

\hspace*{1.5em}\promptvar{profile\_patch: \textbraceleft{}merge, modify, add, remove\textbraceright{}}
\end{quote}

These prompt designs embody the framework's core philosophy: guiding LLMs to perform structured user modeling while ensuring profile update stability through strict operation ordering and quantity constraints.

\section{Implementation Details}
\label{sec:impl_details}

Table~\ref{tab:impl_details} summarizes the experimental configuration details, including the backbone model, decoding settings, retrieval parameters, and failure handling.

\begin{table}[H]
\caption{Implementation Details for Reproducibility}
\label{tab:impl_details}
\centering
\footnotesize
\setlength{\tabcolsep}{3pt}
\begin{tabular}{p{2.0cm}p{5.7cm}}
\toprule
\textbf{Item} & \textbf{Setting} \\
\midrule
LLM calls & Each adaptive prediction step requires three LLM calls: prediction, evaluation, and reflection. \\
Backbone & \textit{THUDM/GLM-4-9B-0414} (default backbone); generator and evaluator use the same model. \\
Decoding & Temperature 0.2, maximum tokens 1024, and seed 42. \\
Metrics & \textit{BAAI/bge-small-zh-v1.5} loaded through SentenceTransformer from the local model directory; normalized 512-dimensional vectors. The same checkpoint is used for BERTScore with four layers and for cosine embedding similarity. \\
Memory & FAISS IndexFlatIP over normalized embeddings. The query is the current original post, retrieval filters cosine similarity $\geq 0.5$, and returns top-$k{=}5$. \\
Profile patch & JSON outputs are extracted, repaired for common format errors, and retried up to five times. Empty patches are no-ops; invalid or conflicting operations are skipped. \\
Failures & Unresolved processing failures are retained as zero-score placeholders rather than dropped, yielding a conservative estimate. \\
Language & Runtime prompts and Weibo inputs are Chinese; no input translation is applied. Appendix~\ref{sec:prompts} reports condensed English renderings for presentation. \\
\bottomrule
\end{tabular}
\end{table}

\clearpage

\section{Full Paired Statistical Results}
\label{sec:full_stats}

Table~\ref{tab:full_stats} reports the per-metric paired test results for all 36 comparisons between DP+DM and the four ablation controls.

\begin{table*}[!t]
\caption{Full paired statistical results of the mechanism ablation (256 users). The DP+DM and control columns report per-user means over the 90 test records; $p$ values are corrected as indicated; $r_{rb}$ is the matched-pairs rank-biserial correlation.}
\label{tab:full_stats}
\centering
\scriptsize
\setlength{\tabcolsep}{3pt}
\begin{tabular}{l|ccccccc}
\toprule
\textbf{Comparison} & \textbf{Metric} & \textbf{DP+DM} & \textbf{Control} & $\Delta$ & \textbf{$p$ (Bonf.)} & \textbf{$p$ (BH)} & \textbf{$r_{rb}$} \\
\midrule
vs SP+DM & ROUGE-L & 0.145 & 0.137 & +0.008 & $3.12\times10^{-2}$ & $1.95\times10^{-3}$ & 0.226 \\
vs SP+DM & BERTScore & 0.501 & 0.494 & +0.007 & $3.04\times10^{-1}$ & $9.51\times10^{-3}$ & 0.173 \\
vs SP+DM & Embed Sim & 0.536 & 0.528 & +0.008 & $6.50\times10^{-2}$ & $2.84\times10^{-3}$ & 0.210 \\
vs SP+DM & Semantic & 3.628 & 3.526 & +0.102 & $1.13\times10^{-2}$ & $1.41\times10^{-3}$ & 0.248 \\
vs SP+DM & Emotion & 4.328 & 4.200 & +0.128 & $2.66\times10^{-1}$ & $9.50\times10^{-3}$ & 0.176 \\
vs SP+DM & Stance & 4.040 & 3.907 & +0.133 & $6.81\times10^{-2}$ & $2.84\times10^{-3}$ & 0.209 \\
vs SP+DM & Style & 3.638 & 3.573 & +0.066 & $5.15\times10^{-1}$ & $1.43\times10^{-2}$ & 0.159 \\
vs SP+DM & Focus & 2.792 & 2.650 & +0.142 & $4.54\times10^{-4}$ & $1.14\times10^{-4}$ & 0.304 \\
vs SP+DM & LLM-Avg & 3.685 & 3.571 & +0.114 & $2.22\times10^{-2}$ & $1.85\times10^{-3}$ & 0.233 \\
vs SP+SM & ROUGE-L & 0.145 & 0.126 & +0.019 & $6.42\times10^{-13}$ & $1.61\times10^{-13}$ & 0.546 \\
vs SP+SM & BERTScore & 0.501 & 0.487 & +0.014 & $2.37\times10^{-8}$ & $1.98\times10^{-9}$ & 0.439 \\
vs SP+SM & Embed Sim & 0.536 & 0.521 & +0.015 & $2.49\times10^{-7}$ & $1.56\times10^{-8}$ & 0.409 \\
vs SP+SM & Semantic & 3.628 & 3.501 & +0.127 & $5.85\times10^{-2}$ & $1.63\times10^{-3}$ & 0.213 \\
vs SP+SM & Emotion & 4.328 & 4.091 & +0.237 & $3.33\times10^{-6}$ & $1.39\times10^{-7}$ & 0.377 \\
vs SP+SM & Stance & 4.040 & 3.774 & +0.266 & $8.20\times10^{-9}$ & $1.03\times10^{-9}$ & 0.453 \\
vs SP+SM & Style & 3.638 & 3.510 & +0.129 & $1.65\times10^{-3}$ & $5.16\times10^{-5}$ & 0.283 \\
vs SP+SM & Focus & 2.792 & 2.590 & +0.202 & $5.04\times10^{-6}$ & $1.80\times10^{-7}$ & 0.372 \\
vs SP+SM & LLM-Avg & 3.685 & 3.493 & +0.192 & $1.17\times10^{-6}$ & $5.84\times10^{-8}$ & 0.390 \\
vs DP+NM & ROUGE-L & 0.145 & 0.092 & +0.053 & $4.69\times10^{-38}$ & $1.17\times10^{-38}$ & 0.946 \\
vs DP+NM & BERTScore & 0.501 & 0.470 & +0.031 & $1.39\times10^{-25}$ & $1.74\times10^{-26}$ & 0.776 \\
vs DP+NM & Embed Sim & 0.536 & 0.511 & +0.025 & $1.73\times10^{-16}$ & $7.21\times10^{-18}$ & 0.618 \\
vs DP+NM & Semantic & 3.628 & 3.255 & +0.373 & $1.34\times10^{-16}$ & $6.68\times10^{-18}$ & 0.627 \\
vs DP+NM & Emotion & 4.328 & 3.980 & +0.348 & $1.22\times10^{-11}$ & $3.39\times10^{-13}$ & 0.519 \\
vs DP+NM & Stance & 4.040 & 3.655 & +0.385 & $4.75\times10^{-15}$ & $1.70\times10^{-16}$ & 0.593 \\
vs DP+NM & Style & 3.638 & 3.187 & +0.452 & $5.11\times10^{-22}$ & $4.26\times10^{-23}$ & 0.721 \\
vs DP+NM & Focus & 2.792 & 2.422 & +0.369 & $4.12\times10^{-12}$ & $1.29\times10^{-13}$ & 0.531 \\
vs DP+NM & LLM-Avg & 3.685 & 3.300 & +0.385 & $7.36\times10^{-19}$ & $4.60\times10^{-20}$ & 0.662 \\
vs SP+NM & ROUGE-L & 0.145 & 0.083 & +0.062 & $1.88\times10^{-38}$ & $4.70\times10^{-39}$ & 0.951 \\
vs SP+NM & BERTScore & 0.501 & 0.464 & +0.036 & $3.80\times10^{-22}$ & $3.17\times10^{-23}$ & 0.721 \\
vs SP+NM & Embed Sim & 0.536 & 0.505 & +0.031 & $2.91\times10^{-13}$ & $9.10\times10^{-15}$ & 0.554 \\
vs SP+NM & Semantic & 3.628 & 3.150 & +0.478 & $4.41\times10^{-18}$ & $2.21\times10^{-19}$ & 0.649 \\
vs SP+NM & Emotion & 4.328 & 3.807 & +0.521 & $8.73\times10^{-12}$ & $2.43\times10^{-13}$ & 0.522 \\
vs SP+NM & Stance & 4.040 & 3.530 & +0.510 & $2.24\times10^{-13}$ & $8.01\times10^{-15}$ & 0.559 \\
vs SP+NM & Style & 3.638 & 3.044 & +0.594 & $1.45\times10^{-27}$ & $1.81\times10^{-28}$ & 0.805 \\
vs SP+NM & Focus & 2.792 & 2.289 & +0.503 & $6.97\times10^{-16}$ & $2.90\times10^{-17}$ & 0.612 \\
vs SP+NM & LLM-Avg & 3.685 & 3.164 & +0.521 & $1.71\times10^{-20}$ & $1.07\times10^{-21}$ & 0.691 \\
\bottomrule
\end{tabular}
\end{table*}

\bibliographystyle{IEEEtran}
\bibliography{references}

\begin{thebibliography}{10}
\providecommand{\url}[1]{#1}
\csname url@samestyle\endcsname
\providecommand{\newblock}{\relax}
\providecommand{\bibinfo}[2]{#2}
\providecommand{\BIBentrySTDinterwordspacing}{\spaceskip=0pt\relax}
\providecommand{\BIBentryALTinterwordstretchfactor}{4}
\providecommand{\BIBentryALTinterwordspacing}{\spaceskip=\fontdimen2\font plus
\BIBentryALTinterwordstretchfactor\fontdimen3\font minus
  \fontdimen4\font\relax}
\providecommand{\BIBforeignlanguage}[2]{{%
\expandafter\ifx\csname l@#1\endcsname\relax
\typeout{** WARNING: IEEEtran.bst: No hyphenation pattern has been}%
\typeout{** loaded for the language `#1'. Using the pattern for}%
\typeout{** the default language instead.}%
\else
\language=\csname l@#1\endcsname
\fi
#2}}
\providecommand{\BIBdecl}{\relax}
\BIBdecl

\bibitem{lazer2009computational}
D.~Lazer, A.~Pentland, L.~Adamic, S.~Aral, A.-L. Barab{\'a}si, D.~Brewer,
  N.~Christakis, N.~Contractor, J.~Fowler, M.~Gutmann \emph{et~al.},
  ``Computational social science,'' \emph{Science}, vol. 323, no. 5915, pp.
  721--723, 2009.

\bibitem{conte2012manifesto}
R.~Conte, N.~Gilbert, G.~Bonelli, C.~Cioffi-Revilla, G.~Deffuant, J.~Kertesz,
  V.~Loreto, S.~Moat, J.-P. Nadal, A.~Sanchez \emph{et~al.}, ``Manifesto of
  computational social science,'' \emph{The European Physical Journal Special
  Topics}, vol. 214, no.~1, pp. 325--346, 2012.

\bibitem{koren2009matrix}
Y.~Koren, R.~Bell, and C.~Volinsky, ``Matrix factorization techniques for
  recommender systems,'' \emph{Computer}, vol.~42, no.~8, pp. 30--37, 2009.

\bibitem{zhou2018deep}
G.~Zhou, X.~Zhu, C.~Song, Y.~Fan, H.~Zhu, X.~Ma, Y.~Yan, J.~Jin, H.~Li, and
  K.~Gai, ``Deep interest network for click-through rate prediction,'' in
  \emph{Proceedings of the 24th ACM SIGKDD International Conference on
  Knowledge Discovery \& Data Mining}, 2018, pp. 1059--1068.

\bibitem{zhou2019deep}
G.~Zhou, N.~Mou, Y.~Fan, Q.~Pi, W.~Bian, C.~Zhou, X.~Zhu, and K.~Gai, ``Deep
  interest evolution network for click-through rate prediction,'' in
  \emph{Proceedings of the AAAI Conference on Artificial Intelligence},
  vol.~33, 2019, pp. 5941--5948.

\bibitem{sun2019bert4rec}
F.~Sun, J.~Liu, J.~Wu, C.~Pei, X.~Lin, W.~Ou, and P.~Jiang, ``{BERT4Rec}:
  Sequential recommendation with bidirectional encoder representations from
  transformer,'' in \emph{Proceedings of the 28th ACM International Conference
  on Information and Knowledge Management}, 2019, pp. 1441--1450.

\bibitem{fan2021continuous}
Z.~Fan, Z.~Liu, J.~Zhang, Y.~Xiong, L.~Zheng, and P.~S. Yu, ``Continuous-time
  sequential recommendation with temporal graph collaborative transformer,'' in
  \emph{Proceedings of the 30th ACM International Conference on Information \&
  Knowledge Management}, 2021, pp. 433--442.

\bibitem{kumar2019predicting}
S.~Kumar, X.~Zhang, and J.~Leskovec, ``Predicting dynamic embedding trajectory
  in temporal interaction networks,'' in \emph{Proceedings of the 25th ACM
  SIGKDD International Conference on Knowledge Discovery \& Data Mining}, 2019,
  pp. 1269--1278.

\bibitem{park2023generative}
J.~S. Park, J.~C. O'Brien, C.~J. Cai, M.~R. Morris, P.~Liang, and M.~S.
  Bernstein, ``Generative agents: Interactive simulacra of human behavior,'' in
  \emph{Proceedings of the 36th Annual ACM Symposium on User Interface Software
  and Technology}, 2023, pp. 1--22.

\bibitem{gao2023s3}
C.~Gao, X.~Lan, Z.~Lu, J.~Mao, J.~Piao, H.~Wang, D.~Jin, and Y.~Li, ``{S3}:
  Social-network simulation system with large language model-empowered
  agents,'' \emph{arXiv preprint arXiv:2307.14984}, 2023.

\bibitem{wang2023recagent}
L.~Wang, J.~Zhang, H.~Yang, Z.~Chen, J.~Tang, Z.~Zhang, X.~Chen, Y.~Lin,
  R.~Song, W.~X. Zhao, J.~Xu, Z.~Dou, J.~Wang, and J.-R. Wen, ``User behavior
  simulation with large language model based agents,'' \emph{arXiv preprint
  arXiv:2306.02552}, 2023.

\bibitem{li2025omcot}
K.~Li, C.~Dai, W.~Zhou, and S.~Hu, ``{LLM}-based behavior prediction for social
  media users with continuous memory,'' in \emph{Proceedings of the 14th
  International Joint Conference on Natural Language Processing and the 4th
  Conference of the Asia-Pacific Chapter of the Association for Computational
  Linguistics}, 2025, pp. 459--474.

\bibitem{schwager2025ccp}
N.~Schwager, S.~M{\"u}nker, A.~Plum, and A.~Rettinger, ``Towards simulating
  social media users with {LLMs}: Evaluating the operational validity of
  conditioned comment prediction,'' in \emph{The Proceedings for the 15th
  Workshop on Computational Approaches to Subjectivity, Sentiment Social Media
  Analysis ({WASSA} 2026)}, 2026, pp. 208--221.

\bibitem{grieves2014digital}
M.~Grieves, ``Digital twin: Manufacturing excellence through virtual factory
  replication application,'' White paper, 2014.

\bibitem{tao2019digital}
F.~Tao, J.~Cheng, Q.~Qi, M.~Zhang, H.~Zhang, and F.~Sui, ``Digital twin in
  industry: State-of-the-art,'' \emph{{IEEE} Transactions on Industrial
  Informatics}, vol.~15, no.~4, pp. 2405--2415, 2019.

\bibitem{epstein2006generative}
J.~M. Epstein, \emph{Generative Social Science: Studies in Agent-Based
  Computational Modeling}.\hskip 1em plus 0.5em minus 0.4em\relax Princeton
  University Press, 2006.

\bibitem{argyle2023out}
L.~P. Argyle, E.~C. Busby, N.~Fulda, J.~R. Gubler, C.~Rytting, and D.~Wingate,
  ``Out of one, many: Using language models to simulate human samples,''
  \emph{Political Analysis}, vol.~31, no.~3, pp. 337--351, 2023.

\bibitem{horton2023large}
J.~J. Horton, ``Large language models as simulated economic agents: What can we
  learn from {H}omo {S}ilicus?'' National Bureau of Economic Research, Tech.
  Rep. w31122, 2023.

\bibitem{rasheed2020digital}
A.~Rasheed, O.~San, and T.~Kvamsdal, ``Digital twin: Values, challenges and
  enablers from a modeling perspective,'' \emph{IEEE Access}, vol.~8, pp.
  21\,980--22\,012, 2020.

\bibitem{shao2023character}
Y.~Shao, L.~Li, J.~Dai, and X.~Qiu, ``Character-{LLM}: A trainable agent for
  role-playing,'' in \emph{Proceedings of the 2023 Conference on Empirical
  Methods in Natural Language Processing}, 2023, pp. 13\,153--13\,187.

\bibitem{wang2024rolellm}
N.~Wang, Z.~Peng, H.~Que, J.~Liu, W.~Zhou, Y.~Wu, H.~Guo, R.~Gan, Z.~Ni,
  J.~Yang, M.~Zhang, Z.~Zhang, W.~Ouyang, K.~Xu, W.~Huang, J.~Fu, and J.~Peng,
  ``{RoleLLM}: Benchmarking, eliciting, and enhancing role-playing abilities of
  large language models,'' in \emph{Findings of the Association for
  Computational Linguistics: ACL 2024}, 2024, pp. 14\,743--14\,777.

\bibitem{tseng2024two}
Y.-M. Tseng, Y.~Huang, W.-Y. Hsiao, and Y.-N. Chen, ``Two tales of persona in
  {LLMs}: A survey of role-playing and personalization,'' \emph{arXiv preprint
  arXiv:2406.01171}, 2024.

\bibitem{shinn2023reflexion}
N.~Shinn, F.~Cassano, A.~Gopinath, K.~Narasimhan, and S.~Yao, ``Reflexion:
  Language agents with verbal reinforcement learning,'' \emph{Advances in
  Neural Information Processing Systems}, vol.~36, 2023.

\bibitem{madaan2023selfrefine}
A.~Madaan, N.~Tandon, P.~Gupta, S.~Hallinan, L.~Gao, S.~Wiegreffe, U.~Alon,
  N.~Dziri, S.~Prabhumoye, Y.~Yang \emph{et~al.}, ``Self-refine: Iterative
  refinement with self-feedback,'' \emph{Advances in Neural Information
  Processing Systems}, vol.~36, 2023.

\bibitem{lin2004rouge}
C.-Y. Lin, ``{ROUGE}: A package for automatic evaluation of summaries,'' in
  \emph{Text summarization branches out}, 2004, pp. 74--81.

\bibitem{zhang2019bertscore}
T.~Zhang, V.~Kishore, F.~Wu, K.~Q. Weinberger, and Y.~Artzi, ``{BERT}score:
  Evaluating text generation with {BERT},'' in \emph{International Conference
  on Learning Representations}, 2020.

\bibitem{reimers2019sentence}
N.~Reimers and I.~Gurevych, ``Sentence-{BERT}: Sentence embeddings using
  {S}iamese {BERT}-networks,'' in \emph{Proceedings of the 2019 Conference on
  Empirical Methods in Natural Language Processing and the 9th International
  Joint Conference on Natural Language Processing}, 2019, pp. 3982--3992.

\bibitem{benjamini1995controlling}
Y.~Benjamini and Y.~Hochberg, ``Controlling the false discovery rate: a
  practical and powerful approach to multiple testing,'' \emph{Journal of the
  Royal Statistical Society: Series B}, vol.~57, no.~1, pp. 289--300, 1995.

\bibitem{kerby2014simple}
D.~S. Kerby, ``The simple difference formula: An approach to teaching
  nonparametric correlation,'' \emph{Comprehensive Psychology}, vol.~3, pp.
  11--IT, 2014.

\bibitem{artstein2008inter}
R.~Artstein and M.~Poesio, ``Inter-coder agreement for computational
  linguistics,'' \emph{Computational Linguistics}, vol.~34, no.~4, pp.
  555--596, 2008.

\bibitem{pavlick2019inherent}
E.~Pavlick and T.~Kwiatkowski, ``Inherent disagreements in human textual
  inferences,'' \emph{Transactions of the Association for Computational
  Linguistics}, vol.~7, pp. 677--694, 2019.

\bibitem{liu2023geval}
Y.~Liu, D.~Iter, Y.~Xu, S.~Wang, R.~Xu, and C.~Zhu, ``{G-Eval}: {NLG}
  evaluation using {GPT}-4 with better human alignment,'' in \emph{Proceedings
  of the 2023 Conference on Empirical Methods in Natural Language Processing},
  2023, pp. 2511--2522.

\end{thebibliography}

\end{document}